\documentclass[11pt]{article}
\usepackage[preprint]{acl}
\usepackage{times,latexsym}

\usepackage[T1]{fontenc}
\usepackage[utf8]{inputenc}
\usepackage{microtype,graphicx,amsmath,amssymb,amsthm,booktabs}
\usepackage{url}
\newtheorem{proposition}{Proposition}
\newtheorem{theorem}{Theorem}

\newcommand{\shadeband}[1]{\rlap{\smash{\color{black!10}\rule[-\dp\strutbox]{#1}{\dimexpr\ht\strutbox+\dp\strutbox\relax}}}}
\title{Before Declaring a Winner in LLM Evaluation:\\The Power Limits of Two Aggregate Scores}
\author{Hongwei Zhang \quad Xixin Wu \quad Helen Meng\\
  The Chinese University of Hong Kong}
\hypersetup{pdftitle={Before Declaring a Winner in LLM Evaluation: The Power Limits of Two Aggregate Scores},pdfauthor={Hongwei Zhang, Xixin Wu, Helen Meng}}

\begin{document}
\maketitle
\raggedbottom

\begin{abstract}
When two language models are evaluated on the same benchmark subset, their scores generally do not reveal how often exactly one model succeeds. We quantify how omitting this disagreement count limits the probability of identifying the full-benchmark winner. For a prespecified pair evaluated on a uniform sample drawn without replacement, we derive a finite-sample upper bound on the power of any test that uses only the two success totals and controls the probability of a false declaration at 2.5\% in each direction. Under local alternatives, a strict power gap between paired and two-score tests can persist as the benchmark grows. In each of three archives, the mean power of the exact McNemar test exceeds the two-score upper bound. Across 74 non-tied SWE-bench Verified pairs, matching the mean power of our monotone paired test (Mono) on 160 tasks requires at least 287 tasks with the totals alone. We recommend reporting one disagreement count per planned pair.

\end{abstract}

\section{Introduction}

Benchmark subsets reduce the cost of evaluating language models. Researchers often assess subsets by how closely they reproduce individual scores \citep{tinybench} or overall rankings \citep{sublime}. For a given pair, evaluators must also decide whether the observed lead justifies declaring a full-benchmark winner.

The distinction matters when scores are close. On MINCE's 1,500-item MMLU subset, the mean absolute change in accuracy across seven calibration models was 0.44 percentage points \citep[Table~1]{das-etal-2026-mince}. Llama-3.1-8B (base) led Qwen2.5-3B-Instruct by 0.12 points on the full benchmark but trailed by 1.47 on the subset.

\begin{figure}[t]
\centering
\includegraphics[width=\linewidth]{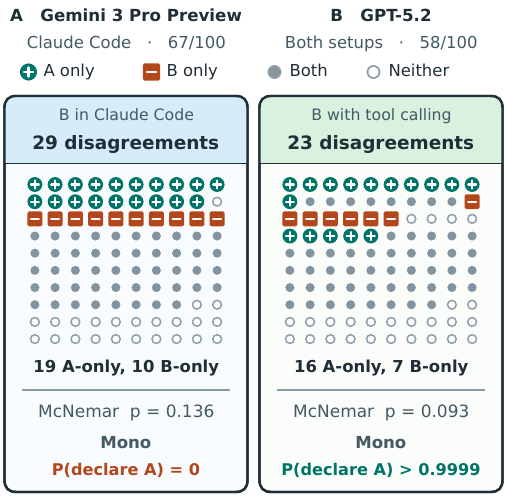}
\caption{\textbf{Identical scores, different paired outcomes.} Tasks align across panels. Neither exact McNemar test rejects at 5\%. The last row gives Mono's probability of declaring A with the counts fixed and only the test randomized. We selected this example retrospectively. The full winner and the seed selection procedure are unknown (\S\ref{sec:setup}).}

\label{fig:equal}
\end{figure}

A sample ranking can reverse even when all paired outcomes are available. These outcomes help us assess how sensitive the lead is to the choice of tasks. At fixed full scores, the lead varies more across uniform samples of the same size when the systems disagree more often.

Figure~\ref{fig:equal} uses task-level outcomes from the Open Agent Leaderboard \citep{bandel}. Matching records by task ID, we count 67 successes for Gemini and 58 for each of two GPT-5.2 configurations on the same 100 SWE-bench Verified tasks (Appendix~\ref{app:sources}). Exactly one system succeeded on 29 tasks in one comparison and 23 in the other.

Given the sample size and success totals, the disagreement count determines the paired table. Concurrent work characterizes which exact McNemar decisions are compatible with the totals alone \citep[2026]{aggregate}. This leaves open how much power any valid test can attain from the two totals alone.

We fix the binary outcomes of a prespecified pair on a finite benchmark and draw one shared sample uniformly without replacement. A test may declare either system the winner or defer. On every benchmark, the probability of a false declaration in each direction must be at most 2.5\%. Power is the probability of declaring the correct winner over sampling and test randomization.

We derive a finite-sample upper bound for all such two-score tests. Under local alternatives with positive limiting proportions in all four cells, our monotone paired test (Mono) retains a strict power advantage as the benchmark grows (Theorem~\ref{cor:both}). On SWE-bench Verified, matching Mono's mean power at 160 tasks requires four additional tasks with a standardized paired test and at least 127 more with the totals alone.

\section{Related Work}

\paragraph{Paired evaluation.}
Paired tests account for dependence between systems evaluated on shared items \citep{koehn,dror,paired}. Agreement affects McNemar's power \citep{card} and the precision of score differences \citep{miller}. These effects matter for interpreting small gaps \citep{berg,pvalue,wein}. \citet{kotawala} estimates sample sizes for resolving model pairs, while \citet{liuconverged} examine adjacent SWE-bench ranks.

The concurrent analysis of aggregate scores \citep[2026]{aggregate} fixes McNemar's test and varies the pairing consistent with one report. We fix the population and consider all valid tests of the two totals. We bound the probability of a correct declaration across possible realizations of a single random sample.

\paragraph{Evaluation budgets.}
Subset selection methods aim to reproduce full-benchmark scores or rankings on a limited budget \citep{items,tinybench,sublime,smart}. Active sampling uses earlier observations to choose subsequent tasks \citep{active,purificato-etal-2026-select}, while prediction methods supplement observations with external estimates \citep{ppirank,stratppi,asic}. Replay studies assess specific policies for partial evaluations \citep{huangreplay,pareval}. SySRs and REFRESH allocate queries among models during elimination \citep{sysrs,refresh}. Our comparison holds the pair, budget and sampling design fixed while varying the information in the report.

\paragraph{Exact tests.}
We apply null-mixture bounds \citep{np,emw} to the distribution of the reported totals. Mono combines unconditional calibration \citep{suissa,bs,boos} with order constraints \citep{baas}. Conditional controls draw on election audits \citep{corla}.

\section{Problem Formulation}
\label{sec:problem}

We sample $b<n$ of $n$ tasks uniformly without replacement, leaving $r=n-b$ unobserved. Both systems have fixed binary outcomes on each task.

\paragraph{Paired outcomes.}
Let $A_b,B_b$ be the success totals, $D=A_b-B_b$ the lead and $J$ the number of disagreements in the sample. The exclusive success counts are $(J+D)/2$ and $(J-D)/2$. Joint successes number $C=(A_b+B_b-J)/2$ and the remaining tasks are joint failures.

Write $X_i$ for the difference of the two binary outcomes on task $i$. For a preference vote use $+1$ for A, $-1$ for B and zero for a neutral judgment. The population counterparts of $D,J$ are
\[
 s=\sum_i X_i,\qquad K=\sum_i |X_i|.
\]
The gap in points is $100s/n$. For preferences, publishing wins, losses and ties already reveals $D,J$.

The scores determine the lead but leave its sampling variance uncertain. Since $X_i^2=|X_i|$, the sample sum of squared deviations is $J-D^2/b$. Across draws,
\[
 \operatorname{Var}(D/b)=\frac{n-b}{b(n-1)}
 \left[\frac{K}{n}-\left(\frac{s}{n}\right)^2\right].
\]
For fixed $n,b$ and $s$, a larger $K$ increases the variance without changing the expected gap $s/n$.

\paragraph{Score drift and ranking reversals.}
LearnLM solves 109 of 228 LiveBench tasks \citep{live}. Two Gemini systems each solve 104, disagreeing with LearnLM on 19 and 57 tasks. On random subsets of 73 tasks, individual score distributions match across comparisons, yet LearnLM trails in 14.97\% and 27.58\% of samples. This is the largest reversal-rate difference among 256 matched contrasts, whose mean difference is 1.94 percentage points (\S\ref{sec:loss}).

\paragraph{Decisions and error.}
A test can declare A, declare B or defer. On \emph{every} pool with $s\le0$, the probability of declaring A must be at most $\alpha=.025$. The reflected constraint applies to B. At a full tie, the chance of naming either winner is at most .05. These limits apply to all draws, including deferrals. Error among declarations can be higher \citep{gelman2014design}. For $s>0$, power is the probability of declaring A over draws and any randomization in the test.

\section{Power Limits of Two Scores}
\label{sec:method}

\subsection{An upper bound for any two-score test}

We allow a different rule for each alternative population. Each rule still sees only the two sample totals and must control error on every null population. Any rule deployed across all pairs is among the candidates for each one. Averaging the resulting upper bounds therefore also bounds its mean power.

Let $w,l$ count tasks solved only by A and only by B. Sampling $i$ wins for A, $j-i$ for B and $b-j$ agreements has probability
\begin{equation}\label{eq:mass}
 \frac{\binom wi\binom l{j-i}\binom{n-w-l}{b-j}}{\binom nb}.
\end{equation}

Equation~\ref{eq:mass} counts exclusive successes and pools the two kinds of agreement. A report of totals $x,y$ instead leaves the number $C$ of joint successes unknown. For each feasible $C$, the four cells are
\[
 (x-C,\ y-C,\ C,\ b-x-y+C).
\]
We sum the four-cell sampling probabilities over $C$ to obtain the law of the report (Appendix~\ref{app:four}).

\begin{proposition}[Finite-sample power bound for two-score tests]\label{prop:finite}
Let $p$ be the law of $Y=(A_b,B_b)$ on a pool with $s>0$, and $q_k$ its laws on any finite collection of pools with $s\le0$. For any valid probability $g(Y)$ of declaring A and any $\lambda_k\ge0$,
\begin{equation}\label{eq:cert}
\begin{split}
 \mathbb E_p g \ \le\ &\alpha\sum_k\lambda_k\\
 &+\sum_y\Big[p(y)-\sum_k\lambda_k q_k(y)\Big]_+ .
\end{split}
\end{equation}
\end{proposition}
\begin{proof}
Subtract the weighted null laws from $p$. Each null contributes at most $\lambda_k\alpha$ since $\mathbb E_{q_k}g\le\alpha$. Bound the residual using $0\le g\le1$.
\end{proof}
We denote the resulting two-score upper bound by $U_2$, obtained by choosing weighted null laws that approximate the winning pool's score distribution. Any nonnegative weights give a valid certificate. A paired test with power above $U_2$ establishes a separation even if the bound is loose. Summing over $C$ \emph{before} taking the positive part in Eq.~\ref{eq:cert} restricts the test to the two totals. Taking the positive part separately for each table would let it observe $C$ as well.

Appendix~\ref{app:four} gives rational certificates for the lead alone, the two totals and the full table.

\subsection{Mono, a monotone paired test}
\label{sec:mono}

For each $(n,b)$ we construct a table before sampling. Mono defers on a sample tie. Otherwise, it declares the sample leader if an independent uniform draw on $[0,1)$ falls below $g(J,|D|)$ and defers otherwise. Thus $g$ is the declaration probability conditional on the observed counts.

Neither split in Figure~\ref{fig:equal} reaches McNemar's two-sided 5\% threshold conditional on $J$. Mono can allocate error across values of $J$ because it controls error over repeated samples from each fixed pool.

Changing a vote from $-1$ to 0 or from 0 to 1 must never reduce the chance of declaring A. By this monotonicity, replacing excess losses with ties can only raise that chance, so it suffices to check error on balanced pools. When $|D|>r$, no outcome on the unread tasks can erase the lead and Mono always declares the leader.

We optimize mean power over equally weighted winning compositions $(w,l,n-w-l)$ with $w>l$. The linear program imposes monotonicity, the error constraint on each balanced pool and a lower bound from a conservative starting rule to preserve its large-sample power. We check feasibility with integer arithmetic. The power limit assumes exact arithmetic or a refining grid and does not require an optimal solution (Appendices~\ref{app:asym} and~\ref{app:controls}).

\subsection{When the information loss persists}
\label{sec:theory}

We study leads comparable to sampling noise. Let $H^2=b(1-b/n)$, let $\Phi$ denote the standard normal distribution function and put $z=\Phi^{-1}(1-\alpha)$.

\begin{theorem}[Asymptotic power with paired counts]\label{thm:frac}
Suppose $b,r\to\infty$, $K/n\to v\in(0,1]$ and $bs/(nH)\to a\in(0,\infty)$. Among valid randomized tests based on $(J,D)$, Mono attains the maximum limiting power
\begin{equation}\label{eq:env}
 \Phi(a/\sqrt v-z).
\end{equation}
When $v<1$, no valid sequence using only $D$ attains it.
\end{theorem}

The two totals reveal both $D$ and the sum $J+2C$. Our main result shows that even with this sum, a two-score test cannot attain the paired power limit when all four cells remain well represented.

\begin{theorem}[Strict power loss from reporting two scores]\label{cor:both}
Under Theorem~\ref{thm:frac}, suppose all four binary outcome proportions converge to positive limits. For any valid sequence of randomized tests using only the two sample success totals, the limsup of power is strictly below Eq.~\ref{eq:env}.
\end{theorem}
\paragraph{Proof intuition.}
Under the finite-population central limit theorem \citep{liding}, $D/H$ approaches $N(a,v)$ and $J/b$ estimates $v$. In the limit Mono declares A above the optimal cutoff $z\sqrt v$ for $D/H$. To see why two totals cannot generally recover this cutoff, consider the LiveBench comparisons in \S\ref{sec:problem}. Moving from the first table to the second replaces 19 joint successes and 19 joint failures with 19 additional successes unique to each system. Both totals stay fixed while $K$ increases by 38.

LearnLM leads by five tasks in both comparisons. Starting from a \emph{tie}, the same exchange raises the variance without changing the margins. A two-score test attaining the paired limit would have to use the original cutoff and would err too often on this noisier null. In one example the second null lowers the power bound by over 3.4 percentage points (Appendix~\ref{app:two}).

\section{Experimental Setup}
\label{sec:setup}

\subsection{Observed sample and complete archives}

\paragraph{A public report.}
Figure~\ref{fig:equal} uses public records separate from the archive in Table~\ref{tab:reports}. Of five repeated score pairs, only this one changes Mono's probability of declaring A from zero to over 99\%. The seed selection procedure is undocumented (Appendix~\ref{app:sources}).

\paragraph{Complete records.}
We measure power at about 32\% coverage in three archives with known full scores, treating the recorded outcomes as fixed. On SWE-bench Verified \citep{swe,registry}, we use 13 mini-SWE-agent 2.0.0 submissions and 160 of 500 tasks. For the April 7, 2025 LiveBench judgments \citep{live}, we use 73 of 228 tasks for 55 models with one binary outcome per item. Each of the 78 code generation, 50 completion and 100 typo correction items receives equal weight, unlike the official ranking. On VisualWebArena \citep{vwa}, we sample 55 of 173 tasks for seven RIDGE agents \citep{ridge}, with one archived run per agent per task. We exclude two tab failures and two checker issues.

We fixed the SWE-bench panel, budgets and Mono before data extraction without preregistration. The bounds, derived budgets, Adjusted, matched contrasts, subgroups, update tests and Arena analyses were exploratory.

\paragraph{Updates and preferences.}
We study 27 LiveBench and three web updates with a fully evaluated incumbent. We specified LiveBench version chains by name before computing outcomes. Requiring one result per version on at least 100 shared tasks leaves 21 pairs with 178 tasks and six with 228, excluding three. We round the 32\% budget to whole tasks.

For preferences \citep{mt,arenaOrig,lee2026}, we hold the schedule fixed \citep{frauen}. Two Arena 140K panels \citep{arena140} have 161--318 and 81--160 votes per pair. We compare early and later votes for 24 Arena 100K pairs \citep{arena100}. Both archives informed test development.

\begin{table*}[t]
\centering\small
\setlength{\tabcolsep}{4pt}
\begin{tabular*}{\linewidth}{@{\extracolsep{\fill}}llrrrr@{}}
\toprule
& &\multicolumn{3}{c}{\textbf{Mean power (\%)} $\uparrow$} & \textbf{Updates}\\
\cmidrule(lr){3-5}\cmidrule(l){6-6}
\textbf{Information}&\textbf{Test or bound}&SWE-bench & LiveBench & Web agents & LiveBench\\
& Non-tied pairs &74&1,471&21&25\\
\midrule
Lead & Net &13.75&30.66&5.58&8.71\\
Two scores & Conservative McNemar &12.77&22.34&5.06&6.82\\
& Masked (ablation) &18.63&34.96&15.92&15.72\\
& \emph{Upper bound} $U_2$ &\emph{25.20}&\emph{42.85}&\emph{22.00}&\emph{22.92}\\
\midrule
Two scores and & Exact McNemar &34.16&47.68&25.95&26.54\\
disagreement count & Randomized Sign &38.72&52.21&33.23&31.93\\
& Adjusted &47.07&59.48&43.61&35.27\\
& Mono (deterministic) &46.73&59.51&42.17&37.83\\
\shadeband{\linewidth}&\textbf{Mono (ours)}&\textbf{47.55}&\textbf{60.22}&\textbf{44.09}&\textbf{39.87}\\
& \emph{Four-cell upper bound} &\emph{47.58}&---&---&---\\
\midrule
Gain (pp)&McNemar $-U_2$ &+8.96&+4.83&+3.95&+3.61\\
&Adjusted $-U_2$ &+21.87&+16.63&+21.61&+12.34\\
&Mono $-$ Adjusted &+0.49&+0.74&+0.48&+4.60\\
\bottomrule
\end{tabular*}
\caption{\textbf{Mean power at about 32\% coverage.} $U_2$ bounds all valid tests of the two totals. The four-cell bound covers all valid tests of the paired table and exceeds Mono by less than 0.031 percentage points on SWE-bench. Dashes mark uncomputed bounds. The first two gains are lower bounds against the best two-score test. The third compares paired tests. Differences use unrounded values. Updates exclude the incumbent's full score.}

\label{tab:reports}
\end{table*}
\begin{figure*}[t]
\centering
\includegraphics[width=.98\linewidth]{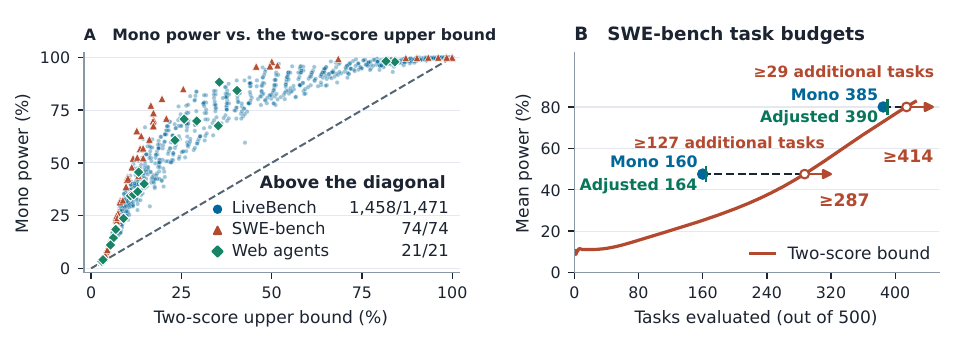}
\caption{\textbf{Power and sample size.} (A) Above the diagonal, Mono exceeds the two-score bound for that pair. (B) Filled circles and ticks mark the budgets for Mono and Adjusted. Arrows give lower bounds on the budgets needed for two-score tests to match that power.}
\label{fig:limits}
\end{figure*}
\paragraph{Metrics.}
We sum probabilities over feasible sample count tables \citep{bowyer}. Score drift averages absolute changes in accuracy over draws and both systems. A reversal occurs when the system with the lower full-benchmark score leads on the sample. We count ties separately. For each test we compute exact probabilities of correct and incorrect declarations and deferral. Archive means weight non-tied pairs equally. Systems and tasks recur across comparisons.

For updates, either declaration at a full tie is wrong. Conditional error divides the probability of an incorrect declaration by that of any declaration. The constraint in \S\ref{sec:problem} limits the numerator on non-ties even when the denominator is small.

\begin{table*}[t]
\centering\small
\setlength{\tabcolsep}{3pt}
\begin{tabular*}{\linewidth}{@{\extracolsep{\fill}}llrrrrrrr@{}}
\toprule
&&\multicolumn{3}{c}{\textbf{Arena, larger pools}}&\multicolumn{3}{c}{\textbf{Smaller pools}}&\textbf{SWE}\\
\cmidrule(lr){3-5}\cmidrule(lr){6-8}\cmidrule(l){9-9}
\textbf{Category}&\textbf{Test}&80&160&160 close&80&$n{-}6$&$n{-}6$ close&160\\
\midrule
Lead only &Net&61.99&88.93&49.78&72.27&89.37&60.40&13.75\\
Conditional &Finite+&64.80&85.47&35.92&68.68&83.62&39.61&39.68\\
&Tie-aware&65.87&89.49&51.82&73.86&89.19&59.75&40.06\\
Standardized &Adjusted&67.27&90.25&54.78&75.36&89.17&59.64&47.07\\
\shadeband{\linewidth}Ours&\textbf{Mono}&\textbf{68.09}&\textbf{90.95}&\textbf{57.96}&\textbf{76.55}&\textbf{90.39}&\textbf{64.19}&\textbf{47.55}\\
\bottomrule
\end{tabular*}
\caption{\textbf{Mean power (\%) by budget.} Close pairs differ by less than 10 percentage points. Larger Arena pools include 127 pairs (26 close), smaller pools 440 (118 close). SWE uses 74 pairs. Finite+ recognizes irreversible leads. Tie-aware caps decisive votes at $J+r$ (Appendix~\ref{app:controls}). Differences use unrounded values.}

\label{tab:abl}
\end{table*}
\subsection{Baselines and ablations}
\label{sec:baselines}

\paragraph{Scores alone.}
\textbf{Net} thresholds $D$ with a common exact cutoff over balanced pools. Given totals $x,y$, the feasible values of $J$ range from $|x-y|$ to $\min(x+y,2b-x-y)$ in steps of two \citep[2026]{aggregate}. We use this set to construct \textbf{Conservative McNemar}, which declares the leader only if exact McNemar rejects for every feasible $J$. \textbf{Masked} uses Mono's smallest call probability over the same set. Neither rule increases the chance of a call under any pairing.

\paragraph{Paired counts.}
The \textbf{exact McNemar test} applies a sign test to the $J$ disagreements \citep{fager}. Given $J$, the fair-binomial upper tail bounds the finite-population null tail above a majority (Appendix~\ref{app:controls}). Randomized Sign uses the remaining error allowance at the boundary. For preference votes, \textbf{Finite+} adds forced calls on irreversible leads to a finite-pool conditional test. \textbf{Tie-aware} caps decisive votes at $J+r$. \textbf{Adjusted} randomizes at a calibrated cutoff for $D/\sqrt{\max(J,\lceil b/H\rceil)}$ over all balanced pools and attains Eq.~\ref{eq:env} asymptotically (Appendix~\ref{app:bridge}). Deterministic Mono calibrates a cutoff on its action probabilities over the same pools.

\paragraph{Known incumbent.}
The \textbf{incumbent} baseline uses the old system's full success count $m$ and the new sample score. Under equality the latter follows a hypergeometric law with $m$ successes in $n$ tasks. We compare inclusive tails with randomized boundaries at size .025. The full score lies outside the information allowed by $U_2$.

\section{Results}
We separate the benefit of retaining paired information from the gain due to the choice of test.
\subsection{How much power do two scores retain?}
\label{sec:loss}

In each of the three archives, the mean power of the exact McNemar test exceeds the average upper bound for all valid two-score tests (Table~\ref{tab:reports}). On SWE-bench Verified at 160 tasks, the difference is 8.96 percentage points (34.16\% versus 25.20\%). McNemar exceeds the bound for 51 of 74 non-tied pairs, including only two of the 15 pairs at adjacent full-score levels.

\paragraph{Withholding the disagreement count.}
Requiring McNemar to reject for every pairing consistent with the two totals reduces mean power to 12.77\% (Appendix Table~\ref{tab:ambiguity}). Taking Mono's lowest declaration probability across compatible pairings reduces its power from 47.55\% to 18.63\%.

When the report includes the disagreement count, Adjusted and Mono each exceed the corresponding upper bound $U_2$ for all 74 SWE-bench pairs. Mono exceeds it for all 21 web-agent pairs and 1,458 of 1,471 LiveBench pairs (Figure~\ref{fig:limits}A). The bound is inconclusive for the remaining 13 pairs.

\paragraph{Positively correlated outcomes.}
Restricting error control to pools with nonnegative correlation between the systems' binary outcomes raises the mean SWE-bench bound to 27.59\%. With a correlation floor of 0.30, the bound rises to 32.61\%, still below the mean power of paired McNemar. Under this last restriction, matching Mono's mean power at 160 tasks requires at least 246 tasks with the totals alone (Appendix~\ref{app:four}).

\begin{figure*}[t]
\centering
\includegraphics[width=.98\linewidth]{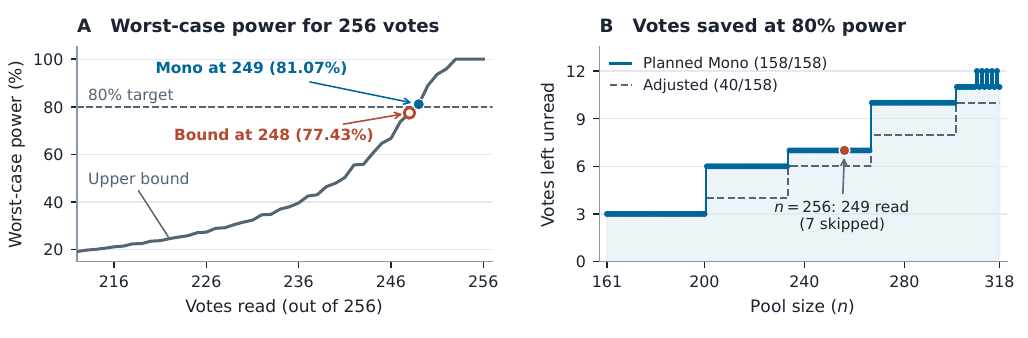}
\caption{\textbf{Worst-case power and minimum budgets.} (A) At 248 reads the upper bound is 77.43\%. At 249 reads Mono guarantees 81.07\%. The target is 80\% power on every pool with a gap of at least three percentage points, allowing neutral votes and 2.5\% error per direction. The binary subproblem gives the upper bound. (B) Planned Mono leaves the maximum number of votes unread at all 158 pool sizes. Adjusted matches it at 40.}
\label{fig:planning}
\end{figure*}
\begin{table*}[t]
\centering\small
\setlength{\tabcolsep}{4pt}
\begin{tabular*}{\linewidth}{@{\extracolsep{\fill}}llrrrrr@{}}
\toprule
&&\textbf{25 non-ties}&\multicolumn{4}{c}{\textbf{All 27 updates}}\\
\cmidrule(lr){3-3}\cmidrule(l){4-7}
\textbf{Information}&\textbf{Rule}&Power&Error&Deferral&Conditional error&Tasks evaluated\\
\midrule
Incumbent total & Deterministic&34.49&0.64&67.42&1.96&77.86\\
&Randomized&37.37&0.85&64.56&2.39&75.91\\
\midrule
Paired sample & Exact McNemar&26.54&0.05&75.38&0.21&83.26\\
&Adjusted&35.27&0.23&67.12&0.70&77.65\\
&Mono (deterministic)&37.83&0.47&64.50&1.32&75.87\\
&Mono&39.87&0.77&62.31&2.05&74.38\\
\midrule
Full + sample totals&Conditional&33.41&0.19&68.87&0.61&78.84\\
\shadeband{\linewidth}Full + paired sample&\textbf{Joint}&\textbf{41.60}&0.37&61.11&0.96&\textbf{73.56}\\
\bottomrule
\end{tabular*}
\caption{\textbf{LiveBench updates (\%).} Conditional and Joint are exploratory rules that use the incumbent's full score. Only power excludes the two ties, on which any declaration is wrong. Error is per draw. Conditional error is the fraction of all declarations that are wrong. Task coverage assumes completion after deferral.}

\label{tab:update}
\end{table*}
\paragraph{Sample size at matched power.}
When tests must control error on all pools, matching Mono's mean power at 160 tasks takes 164 tasks with Adjusted and at least 287 with the totals alone (Figure~\ref{fig:limits}B). For 80\% mean power, the budgets are 385, 390 and at least 414, respectively. The two-score bounds exclude smaller budgets, but whether either is attainable remains unknown.

A budget that achieves the target on average can leave close comparisons unresolved. At 385 tasks, Mono averages 42.67\% power on the 15 adjacent pairs. Only five reach 80\%.

\paragraph{Score accuracy and reversals.}
On SWE-bench, mean absolute score drift is 2.34 percentage points and the sample ranking reverses on 8.98\% of draws. Mono declares the wrong winner on 0.25\% of draws and defers on 52.20\%. To hold score accuracy fixed, we compared LiveBench pairs with identical full scores but disagreement rates at least five points apart. Despite identical marginal score distributions, the pair with more disagreements had more reversals in all 256 contrasts. The median increase was 1.90 percentage points (interquartile range 0.37--2.77, Appendix~\ref{app:drift}).

\paragraph{Preference votes.}
In preference studies, $J$ counts votes favoring either system. When every vote favors one system or the other, $J$ equals the sample size. With 80 votes in the larger Arena pools, Mono gains 1.26 percentage points over the lead-only rule Net when fewer than 20\% of votes are neutral. The gain rises to 11.07 points when at least 30\% are neutral (Appendix~\ref{app:sources}).

\subsection{How much does the paired test matter?}

At 160 SWE-bench tasks, Adjusted exceeds $U_2$ by 21.87 percentage points on average. Mono adds 0.49 points, with Adjusted ahead on 18 pairs. Mono's mean gain over Adjusted is also below one point on both LiveBench and VisualWebArena. On SWE-bench, the upper bound for all valid tests of the four paired counts leaves less than 0.031 points for improvement over Mono (Appendix~\ref{app:four}).

Adjusted avoids solving a linear program but still randomizes at the cutoff. For deterministic decisions, calibrated Mono retains 46.73\% power. Simply rounding at .5 raises directional error to 2.618\%. Relaxing monotonicity barely changes mean power but can reduce the chance of declaring A after a more favorable observation by up to 15.92 points (Appendix~\ref{app:controls}).

With six votes unread, Mono gains 1.23 points over Adjusted across 440 smaller Arena pools and 4.55 on the 118 close pairs (Table~\ref{tab:abl}, Appendix Figure~\ref{fig:regimes}).

\subsection{When is a near census necessary?}\label{sec:worst}

For preference studies, we shift from mean power across pairs (Figure~\ref{fig:limits}) to 80\% power on \emph{every} pool with a gap of at least three points. This takes 249 of 256 votes (Figure~\ref{fig:planning}).

Compare a 128--128 tie with a 132--124 split, the smallest qualifying binary lead. At 248 reads even the best randomized test for these two pools reaches only 77.43\% power at 2.5\% directional error. Any uniform guarantee must cover this pair. With one more vote, Mono guarantees 81.07\% across all qualifying pools, including those with neutral votes.

At each minimum we verify feasibility and exclude every rule with one fewer vote. Subsampling then excludes smaller budgets. The minimum exceeds 96\% of each pool of 161--318 votes. Adjusted attains 40 minima, ordinary Mono 153 and planned Mono all 158 (Appendix~\ref{app:budgets}). We use ordinary Mono throughout the archive analyses.

\subsection{What if the incumbent's score is known?}

\label{sec:release}

The bound $U_2$ does not apply when the incumbent's full score is known. Mono has higher power than the randomized incumbent test on 20 of 25 non-tied LiveBench updates. Mean power rises from 37.37\% to 39.87\% (Table~\ref{tab:update}).

Two exploratory tests condition on the incumbent's sample score. Conditional uses the raw lead. Joint estimates gains and losses separately (Appendix~\ref{app:joint}). Joint reaches 41.60\% mean power and exceeds Mono on 16 pairs. The comparison changes both information and calibration.

\paragraph{Interpreting early decisions.}
Across the 25 non-tied updates, Mono erred on 0.44\% of draws and 1.08\% of all declarations. For the five pairs separated by only one or two tasks, Mono deferred on over 94\% of draws. Among declarations, error rates ranged from 20.56\% to 38.21\% across these pairs (Appendix~\ref{app:updates}).

\paragraph{Evaluation cost.}
For GPT-5.6 to GPT-6 Astra, Mono saves an expected 169.98 agent steps over the incumbent test if either declaration stops evaluation and deferrals trigger completion. If the winner needs a full record, only an incumbent win can stop evaluation early. The successor wins overall, so the remaining saving of 0.11 steps comes entirely from incorrect early rejections (Appendix Table~\ref{tab:agents}).

\section{Reporting and Using Paired Counts}
\label{sec:tool}

\subsection{Reporting and reproducing a comparison}

Concurrent work recommends reporting disagreements against a reference system \citep[2026]{aggregate}. For each prespecified pair on a shared uniform sample without replacement, report the benchmark size $n$, the sample size $b$, the two success counts $A_b,B_b$ and the disagreement count $J$. Include the benchmark version, system configurations, scoring rules and sampling design \citep{sensitivity,olmes}.

Figure~\ref{fig:equal} (right) gives
\[
\boxed{(n,b,A_b,B_b,J)=(500,100,67,58,23)}.
\]
The nine-task lead and 23 disagreements imply that A alone succeeded on 16 tasks and B alone on seven. Both systems succeeded on 51 tasks and both failed on 26.

Given the five integers and Mono's decision table, a reader can recover the probability of declaring the sample leader without access to individual task outcomes. Reproducing the decision itself also requires the original random draw. We checked this on a shared sample of 73 LiveBench tasks. Using the reported counts, saved decision tables and random draws, we reproduced the probabilities and decisions for all 1,485 pairs of 55 models.

For a leaderboard with a designated reference system, one disagreement count per challenger supports all planned comparisons against that reference. Comparing two challengers generally requires their own disagreement count. Selecting pairs after inspecting the results requires separate error control.

\subsection{Planning and sampling assumptions}

A budget chosen for an archive average can be misleading for a close pair. In planning a comparison, specify the smallest gap that matters and whether the desired power must hold for every pool with at least that gap. For each pool size from 161 to 318 preference votes, we identified the minimum budget that meets the uniform power target in \S\ref{sec:worst}. Ordinary Mono attains this minimum at 153 of the 158 sizes. At the other five, we calibrated the decision table with additional power constraints (Appendix~\ref{app:budgets}).

Specify in advance how to handle deferrals. One option is to evaluate the remaining tasks and report the full result. When assessing such a policy on historical records, report both the deferral rate and the fraction of declarations that were wrong. The distinction matters for close pairs, where even a small number of mistakes can account for a large share of declarations (\S\ref{sec:release}).

The counts reconstruct the paired table for any shared binary sample. The error guarantee depends on a single uniform draw without replacement. For example, choosing the subset that best reproduces reference scores from several draws changes the sampling distribution and requires separate calibration.

\section{Conclusion}

Two success totals determine the observed lead but generally leave its sampling variance unknown. In three evaluation archives, the mean power of the exact McNemar test with paired counts exceeded the upper bound on mean power for all valid two-score tests. Under the local alternatives of Theorem~\ref{cor:both}, Mono and Adjusted retain a strict power advantage over two-score tests as the benchmark grows.

On SWE-bench Verified, matching Mono's mean power at 160 tasks required four more tasks with Adjusted and at least 127 more with the totals alone. For these comparisons, retaining the disagreement count mattered more for the budget than choosing between the two paired tests. With the two scores and sample size already available, one extra count per planned pair lets readers reconstruct the paired table and assess the evidence for a lead.

\clearpage
\section*{Limitations}
Our guarantees apply to one prespecified comparison with fixed, equally weighted binary outcomes or win, loss and tie votes. They cover uniform sampling without replacement and test randomization. New tasks, new users and independent reruns of stochastic systems introduce additional uncertainty. Continuous scores and weighted rubrics require separate calibration. A known full score, external predictors or additional samples can change attainable power. Repeated looks and comparisons selected after sampling require separate error control \citep{stark,wor}.

\section*{Ethical Considerations}
We reused benchmark results and archived preferences without collecting new judgments. We share aggregate counts and omit prompts, user identifiers and individual votes. The preferences reflect the users and matchups in each archive (Appendix~\ref{app:sources}).

\paragraph{AI Assistance.}
We used generative AI to assist with literature review, proof checking, code development, and figure preparation. We also used it to improve the clarity and consistency of the manuscript. All results and final content were reviewed and verified by the authors.

{\raggedright
\bibliography{references}
}

\appendix
\section{Power as sample and remainder grow}
\label{app:asym}

We take $\alpha\in(0,1/2)$ and positive leads, reflecting for negative leads. Tests may randomize. Mono's limiting guarantees use only feasibility and its lower bound.

\subsection{Constructing the lower bound}

In a tie with $m$ decisive votes, let $T_m$ be the randomized level-$\alpha$ upper tail of $D$. Plug in the nearest even count $m(j)$ to $nj/b$ to obtain $P(j,d)=T_{m(j)}(d)$. For each $K$ let $H_K$ have $\lfloor K/2\rfloor$ wins among $K$ decisive records and $L_K$ be the probability of calling A under $H_K$ using $P$. Put $\delta=\alpha/(1+\min(n,b^2))$. Retain in $C(j)$ all feasible $K$ for which both inclusive hypergeometric tails of $J$ at $j$ exceed $\delta/2$. For $0<d\le r$ set
\begin{equation}\label{eq:local}
 L(j,d)=P(j,d)\min\left\{1,\min_{K\in C(j)}
               \frac{\alpha-\delta}{L_K}\right\},
\end{equation}
ignoring zero denominators. Keep the forced calls when $d>r$ and set the rule to zero for $d\le0$.

\begin{theorem}[Finite validity]\label{thm:valid}
The local rule has directional error at most $\alpha$ for every population.
\end{theorem}
\begin{proof}
At fixed $K$, changing losses to wins preserves $J$ and increases $D$ weakly. Thus $H_K$ maximizes null calls for $P,L$. Forced positive calls are impossible under the null. When $K\in C(J)$ the unconditional contribution is at most $L_K(\alpha-\delta)/L_K$ by nonnegativity, or zero if $L_K=0$. Each tail excludes the true $K$ with probability at most $\delta/2$.
\end{proof}
Set $M(x)=\min_{y\succeq x}L(y)$ over vote improvements, including $x$. This greatest monotone minorant preserves forced calls and only removes others.

Using $m(J)$ directly in the plug-in rule exceeds the .025 error limit in 460 of the 462 Arena and planning designs, reaching .0553. Mono uses $M$ as a feasible starting point. To preserve its limiting power, the linear program in \S\ref{sec:mono} imposes, for $0<d\le r$,
\begin{equation}\label{eq:floor}
 g(j,d)\ge \max\{0,M(j,d)-1/\sqrt b\}.
\end{equation}
The slack vanishes as the sample grows. Exact feasibility suffices for error control regardless of the optimizer's objective value.

\subsection{Attaining the limit}

Write $f_n=b/n$, $a_n=bs/(nH)$. Now $s/n=O(1/\sqrt b)$, and the population variance with divisor $n$ is $K/n-(s/n)^2\to v$. The largest squared deviation is bounded, so dividing it by the variance times $\min(b,r)$ gives a vanishing ratio. The finite population central limit theorem \citep[Theorem~1]{liding} and hypergeometric concentration give
\[
 D/H\Rightarrow N(a,v),\quad J/b,\ (K-J)/r\to v
\]
with the last two limits in probability. The same theorem at balanced populations with decisive fraction tending to $u>0$ gives standardized critical boundary $z\sqrt u+o(1)$ by continuity. At $H_K$ with $K/n\to u>0$, $m(J)/n\to u$ and a lead of $-1$ has negligible standardized effect. Thus $L_K\to\alpha$ by Slutsky's theorem, without independence of the estimated cutoff.

For every $j\ge cb$ with fixed $c>0$, a union bound over subsets of draws gives
\[
 \Pr_K(J\ge j)\le \binom bj(K/n)^j
 \le (eK/(cn))^j .
\]
If $K/n\le c/(2e)$ the bound is at most $2^{-cb}$, eventually below $\delta/2$. Every retained fraction is therefore bounded away from zero. By subsequences the correction in Eq.~\ref{eq:local} tends uniformly to one in this range. The post hoc $b^2$ cap handles vanishing fractions without affecting any reported design.

Take sample cells with $j/b\to v$ and $d/H>z\sqrt v+\epsilon$ for a fixed $\epsilon>0$. Choose a minimizing improved cell $(j',d')$ in $M$. Then
\[
 d'\ge d+|j'-j|,\quad j'\ge d'\implies j'\ge j/2 .
\]
Along any subsequence we can extract a further subsequence with $d'/H$ bounded or tending to infinity. In the first case $j'/b\to v$ since $H/b\to0$, and the boundary is exceeded eventually. In the second, every boundary is $O(H)$ by the null variance bound. Thus $M\to1$ in both cases. Equation~\ref{eq:floor} gives the same limit for Mono. Applying the alternative central limit theorem and letting $\epsilon\downarrow0$ proves the power lower bound.

\subsection{Power bound for tests of the lead and disagreement count}

Compare $H_K$ to the alternative at the same $K$. Given $j$, the hypergeometric family has monotone likelihood ratio in the sampled wins. This follows by dividing consecutive population likelihoods, with new support on the high side. An upper tail is therefore optimal at each conditional size $u$. For every sequence $j/b,(K-j)/r\to v$ the conditional laws of $D/H$ tend to $N(0,v)$ and $N(a,v)$. Their means differ by
\[
 \frac{j(s+\mathbf 1_{\{K\text{ odd}\}})}{KH}\to a
\]
and their variances tend to $v$ since $j(K-j)/((K-1)H^2)\to v$. Both $j$ and $K-j$ diverge. The conditional power envelope converges to
\[
 R(u)=\Phi(\Phi^{-1}(u)+a/\sqrt v).
\]
Convergence is uniform on $[0,1]$ by monotonicity and a finite grid, squeezing the endpoints by neighboring interior values. This includes conditional tests reaching cells outside the null support. By concentration of both decisive fractions, the uniform error vanishes in expectation. The two hypotheses have the same distribution of $J$. Concavity of $R$ and the unconditional size constraint now give power at most $R(\alpha)+o(1)$. This also covers $v=1$.

\subsection{Strict loss for net-only rules}
Use $X=D/H$.
Take $0<v<1$. For either population just used, add independent uniform noise on $[-1/2,1/2)$ to $D$ before dividing by $H$. The original integer is recovered by rounding. The resulting densities converge in $L^1$ to the indicated Gaussian densities. To see this, write the sampled positive and negative counts as $(i,h)$, the third count as $b-i-h$, and population proportions as $p_m$ for the three categories. All three limits are positive. Stirling's formula in Eq.~\ref{eq:mass}, uniformly on bounded sets of $y_m=(i_m-bp_m)/H$, gives
\[
 \frac{\exp(-\sum_m y_m^2/(2p_m))}
 {2\pi H^2\sqrt{p_1p_2p_3}}\,(1+o(1)).
\]
Here $\sum_m y_m=0$ and the Taylor remainder is $O(b^{-1/2}+r^{-1/2})$ on each such set since $H\le\min(\sqrt b,\sqrt r)$. Change lattice coordinates to $(i-h,h)$, of determinant one. Jittering both new coordinates over unit cells yields the bivariate normal density in the limit on compacts. Bounded second moments control the tails. Marginalization proves the claim.

Suppose a sequence of net-only rules approached $R(\alpha)$. Apply its positive decision functions to the jittered observation. The $L^1$ result transfers size and power to the normal pair with vanishing error. Write $p,q$ for the null and alternative normal densities and $A=\{X>z\sqrt v\}$. For $\lambda=q(z\sqrt v)/p(z\sqrt v)$, the loss in the Neyman--Pearson objective is
\[
 \int |1_A-\phi_n|\,|q-\lambda p|\to0
\]
by the size bound and convergence of power. The second factor is positive except at the boundary. Thus the decision functions also approach $1_A$ in mean under $N(0,v')$ for any $v<v'<1$, by restricting to compact intervals away from the boundary and then taking limits. Applying the same lattice result to a balanced null with fraction tending to $v'$ gives size tending to $1-\Phi(z\sqrt{v/v'})>\alpha$, a contradiction. This argument also excludes any subsequence attaining the envelope. At $v=1$ Net attains it.

\subsection{Proof of Theorem~\ref{cor:both}}\label{app:two}

Use full-pool counts $(w,l,c,f)$ for A only, B only, both and neither. Let $K=w+l$, $k=\lfloor K/2\rfloor$. Compare the alternative to the balanced null $(k,k,c,f+K-2k)$. Construct a second null by adding $(h,h,-h,-h)$ to the first, with $h=\lfloor\epsilon n\rfloor$ and $\epsilon>0$ smaller than both limiting neutral cell proportions. Both nulls have identical marginal means and decisive fractions tending to $v$ and $v'=v+2\epsilon$.

Write $S_b=A_b+B_b$ and center it at its first-null mean. For all three laws the vector
\[
 (D/H,\ (S_b-b(2k+2c)/n)/H)
\]
has a Gaussian limit with independent components. Indeed $s/n\to0$, the product of the per-task difference and sum equals the difference, and the covariance thus vanishes. The centering error for the alternative is at most $b/(nH)=o(1)$. The first two laws (alternative and first null) have identical limiting variances and means $(a,0)$ and $(0,0)$. Writing $c_0=\lim c/n$, these variances are $v$ and $v+4c_0-(v+2c_0)^2$. At the second null the mean is zero, the first variance rises by $2\epsilon$ and the second falls by $2\epsilon$. Both remain positive.

For arbitrary rules, use the previous Stirling argument with four cells. The prefactor becomes $(2\pi)^{-3/2}H^{-3}(\prod p_i)^{-1/2}$. Transform the first three sample counts to $(D,B_b,C)$, a determinant-one integer map. Jitter in these coordinates, marginalize out $C$, then apply the displayed centering and scaling with $S_b=D+2B_b$. This yields $L^1$ convergence and permits recovery of both integer scores. Jittering $D,S_b$ directly over unit squares would miss their common parity.

Let $q,p_1,p_2$ be the limiting alternative and null densities in coordinates $(X,Y)$ above. The ratio $q/p_1$ increases strictly in $X$ alone. Let $\lambda$ be its value at $X=z\sqrt v$. Recovery and total variation convergence transfer each test to these laws with $o(1)$ error. Hence the argument of Proposition~\ref{prop:finite} bounds the limsup of power for any $t\ge0$ by
\[
 U(t)=\alpha(\lambda+t)+\int(q-\lambda p_1-tp_2)_+.
\]
At zero the positive region $R=\{X>z\sqrt v\}$ has first-null mass $\alpha$, so $U(0)$ equals Eq.~\ref{eq:env}. The boundary has zero mass and $p_2$ dominates the difference quotients in absolute value. Therefore $U'(0+)=\alpha-P_2(R)<0$ since $v'>v$. A fixed small $t>0$ proves strict loss.

\paragraph{Magnitude in one example.}
Take $a=1$, $v=1/4$, $c_0=3/8$, $\epsilon=1/8$ and $\alpha=.025$. Then $\lambda p_1/q=e^{2z-4X}$ and
\[
 q/p_2=\sqrt{4/3}\exp(2-(X-2)^2+Y^2/3).
\]
On $I=\{1.1\le X\le2.9\}$, $(q-\lambda p_1)/p_2$ is at least $\sqrt{4/3}\,e^{1.19}(1-e^{-.4})>1$ since $z<2$. Thus $U(0)-U(1)$, the integral of $\min\{(q-\lambda p_1)_+,p_2\}$ minus $\alpha$, is at least $P_2(I)-.025>.034$ as $X\sim N(0,1/2)$ under $P_2$.

\paragraph{Restricted nulls.}
For limiting margin $m=c_0+v/2$, the two null correlations tend to $1-v/[2m(1-m)]$ and $1-v'/[2m(1-m)]$. Any correlation floor strictly below the first limit admits both nulls for sufficiently small $\epsilon$ and large $n$. This preserves strict loss, with no uniform gap claimed.

\subsection{Comparing the limiting curves}

Net uses the largest cutoff over balanced populations. For $K/n\to0$ the null $D/H$ converges to zero in probability by its variance. At any fixed positive boundary the limiting tail is largest at $v=1$, attainable with $2\lfloor n/2\rfloor$ decisive records. Taking convergent subsequences of maximizing decisive fractions shows that the standardized cutoff tends to $z$.

Forced calls vanish for local leads since $r/H\to\infty$.

Net therefore attains $\Phi((a-z)/\sqrt v)$. For the gain in Eq.~\ref{eq:env} over Net let $x=1/\sqrt v\ge1$. Its derivative in $x$ is
\[
 a\phi(ax-z)-(a-z)\phi((a-z)x),
\]
where $\phi$ is the standard normal density. This is positive for $a\le z$. For $a>z$ the ratio of the two positive terms starts at $a/(a-z)>1$ and tends to zero. Its log derivative is $az-z(2a-z)x<0$. Hence there is exactly one maximum. The result concerns the Net cutoff and local leads. It does not imply monotonicity of the finite gain for every lead or every net-only rule.

\section{Scores used by the baselines}
\label{app:base}

Net thresholds $D$. Adjusted and Scaled threshold $D/\sqrt{\max(J,m)}$ with $m=\lceil b/H\rceil$ and $m=\lceil\sqrt n\rceil$, respectively. Each uses one cutoff across all balanced populations for a given $(n,b)$. Appendix~\ref{app:bridge} proves attainment for Adjusted. Table~\ref{tab:budget} reports the first budget reaching each target.

\section{Controls and implementation}
\label{app:controls}

\subsection{Exact critical values}

On a known balanced population use the positive upper tail of the score, adding masses in descending order. At the first value $h$ where adding the whole mass would exceed $\alpha$, use
\[
 \gamma=(\alpha-\Pr(S_0>h))/\Pr(S_0=h)
\]
for the randomization probability at the boundary of score $S_0$. Extend the cutoff to scores of zero mass by comparing them to $h$. If no such boundary exists, call on every positive score. For a common threshold across nulls choose the largest critical value, breaking ties by the smallest $\gamma$. This implements Net with score $D$, and Adjusted and Scaled by ranking positive squared scores exactly as rational numbers. Both scores increase under a vote improvement. For the step $(j,d)\to(j+1,d+1)$ this follows from $d\le j$ when $d>0$, and the denominator floor preserves the inequality. Forced calls above $r$ do not change size. For the plug-in use the nearest even $m$ to $nj/b$ in $[0,n]$ with upward tie breaking.

\paragraph{Conditional.}
Given $j$, let $m=2\lfloor(j+r)/2\rfloor$. Use the positive-majority randomized upper tail for wins under the hypergeometric law with $m$ decisive records, half wins, and $j$ draws. When $m<j$ the sample is a census and we report its direction. To check this rule, any possible decisive count satisfies $j\le K\le j+r$. At fixed $K$ the worst null uses $\lfloor K/2\rfloor$ wins. If $K$ is odd, deleting a loss can only increase the sampled wins under a common permutation, unless $K=j$, in which case a positive majority is impossible. Between balanced populations of sizes $2a$ and $2a+2$, the larger-to-smaller ratio of masses at $i$ wins is proportional on shared support to
\[
 [(a+1-i)(a+1-j+i)]^{-1}.
\]
It increases with $|2i-j|$, and any new support is at the extremes. By symmetry the positive tails above $j/2$ increase. Thus $m$ gives a worst conditional null. Randomization mixes adjacent tails. This comparison refines the use of a known total as an upper bound on decisive records in conditional auditing \citep{corla}.

\paragraph{Other controls.}
Finite substitutes $2\lfloor n/2\rfloor$ for $m$ with the same census convention. Finite+ adds forced calls. For fixed $j$, the balanced hypergeometric law converges to $\mathrm{Bin}(j,1/2)$ as the even population size tends to infinity. The preceding tail ordering therefore bounds each finite null tail above $j/2$ by the corresponding fair-binomial tail. Exact McNemar is conservative, and mixing adjacent tails gives the same size guarantee for Randomized Sign. When the design forbids ties, the binary control uses a randomized upper tail with $\lfloor n/2\rfloor$ wins and the rest losses. Observing no ties alone cannot justify that control.

\paragraph{Intermediate rules.}
In the column order of Table~\ref{tab:abl}, Local calibrates the plug-in rule and Minorant imposes monotonicity on Local. Fixed $j$ relaxes monotonicity across counts in Mono. No floor removes Eq.~\ref{eq:floor}, adding 0.03 points on SWE-bench.
\begin{center}
\scriptsize
\setlength{\tabcolsep}{1.5pt}
\begin{tabular}{@{}lrrrrrrr@{}}
\toprule
&\multicolumn{3}{c}{Large}&\multicolumn{3}{c}{Small}&SWE\\
&80&160&Close&80&$n{-}6$&Close&160\\
\midrule
Local&66.99&90.43&57.43&75.19&90.20&63.50&45.35\\
Minorant&65.71&90.18&57.19&74.32&76.55&63.48&44.43\\
Fixed $j$&68.09&90.95&57.96&76.55&90.39&64.19&47.55\\
No floor&68.09&90.95&57.96&76.55&90.39&64.19&47.58\\
\bottomrule
\end{tabular}
\end{center}
\subsection{Implementation and validity on the probability grid}

A Dirichlet$(1,1,1)$ mixture makes compositions uniform at both $b$ and $n$. The objective coefficient at $(i,h,b-i-h)$ is proportional to the posterior probability of a positive full lead. Recurse backwards from the full sign with next-category weights $(i+1,h+1,b-i-h+1)$. This prior sets the objective only. Inference uses Eq.~\ref{eq:mass}.

The implementation uses grid denominator $S=10^{12}$. It floors the plug-in probabilities, computes their exact null loads and floors the calibrated probabilities. Denote the resulting monotone minorant by $M_S$. In integer units use the lower bound
\[
 \max\{0, S M_S-\lfloor S/\sqrt b\rfloor\}.
\]
This discrete lower bound is monotone and feasible. Rounding down in the objective recursion costs at most $r/S$ per coefficient. After solving, we restore monotonicity with a reverse pass and correct excess size by shrinking toward the floor. We verify all constraints, including any power targets, with integer masses. The power theorems use exact arithmetic or recalibrated grids with $S\to\infty$. They require neither objective convergence nor asymptotic exactness at fixed $S$.

\paragraph{Ablations.}
The fixed-$j$ rule uses the local floor, checks each $H_K$ and imposes monotonicity only in $d$ at fixed $j$. Improving a vote can then reduce the probability of declaring A in 460 of 462 designs, by up to 15.92 percentage points. Mono prevents such reversals.

\paragraph{Randomized actions.}
The right panel in Figure~\ref{fig:equal} uses an integer threshold of 999998439094. Mono declares A when a single independent uniform integer from $0$ through $S-1$ falls below this threshold. Replaying a decision uses the saved draw. Redrawing the random number changes a decision with probability $2g(1-g)$, averaging 1.34\% on SWE-bench at 160. The calibrated cutoff .689853025049 has worst error 2.439\%.

\begin{table*}[t]
\centering\small
\setlength{\tabcolsep}{4.2pt}
\begin{tabular*}{\linewidth}{@{\extracolsep{\fill}}llrrrrrrrrr@{}}
\toprule
& & &\multicolumn{4}{c}{\textbf{Fixed tests} $\downarrow$}&\multicolumn{4}{c}{\textbf{Information available}}\\
\cmidrule(lr){4-7}\cmidrule(lr){8-11}
\textbf{Pool} & Pairs & Goal (\%) & \textbf{Mono (ours)} & Adjusted & Scaled & Tie-aware & Full & Two totals & $D_{\rm pair}$ & $D_{\rm one}$\\
\midrule
Tasks  & 74 & 47.55 & \textbf{160} & 164 & 171 & 226 & 160 & $\ge287$ & 382 & 402\\
\quad Close  & 61 & 36.46 & \textbf{160} & 164 & 171 & 227 & 160 & $\ge288$ & 383 & 402\\
\midrule
Tasks  & 74 & 80 & \textbf{385} & 390 & 393 & 474 & 384 & $\ge414$ & 475 & 480\\
\quad Close  & 61 & 80 & \textbf{413} & 416 & 416 & 484 & 412 & $\ge426$ & 483 & 486\\
\midrule
Arena 100  & 24 & 80 & \textbf{89} & 92 & 93 & 92 & 89 & -- & 92 & 93\\
\quad Close  & 7 & 80 & \textbf{99} & 99 & 99 & 99 & 99 & -- & 99 & 99\\
\midrule
Arena 180  & 15 & 80 & \textbf{121} & 124 & 124 & 132 & 121 & -- & 137 & 137\\
\quad Close  & 4 & 80 & \textbf{164} & 166 & 167 & 168 & 164 & -- & 168 & 168\\
\bottomrule
\end{tabular*}
\caption{\textbf{Reads for a target mean power.} The two-total column gives necessary lower bounds. The first two goals use unrounded Mono power at 160. Other entries are minima. Full and $D_{\rm pair}$ use pair-specific tests of all counts and of the lead alone, respectively. $D_{\rm one}$ uses a common symmetric lead-only rule. Arena uses the first 100 or 180 votes.}
\label{tab:budget}
\end{table*}

\section{Certifying power and inverting budgets}
\label{app:four}

\subsection{Two published totals}

Let $w,l,a,f$ denote A-only success, B-only success, joint success and joint failure in the full pool. If the two sample scores are $x,y$ successes, their joint probability is
\[
 \frac{\sum_c\binom ac\binom w{x-c}\binom l{y-c}
                  \binom f{b-x-y+c}}{\binom nb}.
\]
Invalid choices contribute zero. Orient the winner positively. Put $K=w+l$, $m=a+\lfloor K/2\rfloor$. At $n=500,b=160$ mix balanced pools $(k,k,h,500-2k-h)$ uniformly over the following sets of $h$, skipping infeasible proposals.

For $k=\min(168,m-16,484-m)$ use $m-k$ alone or with both shifts $\pm14$. The second grid, chosen after inspecting small leads, sets $k=\lfloor K/2\rfloor+d$ and uses
\[
 h\in\{m-k-u,m-k+(K\bmod 2)+u\}
\]
for $(d,u)$ equal to $(1,0),(2,1),(4,2),(8,3)$, $(16,4),(32,6),(64,8),(96,10)$. Apply the same grid to every pair. For each mixture $q$, take the likelihood-ratio boundary multiplier in Eq.~\ref{eq:cert}, spending $\alpha$ in decreasing order of $p/q$ with fractional acceptance on the boundary and free cells first. The smallest bound remains valid because each applies to every valid test. Only the certificate uses full-pool outcomes. Independent enumeration conditional on the first score and exact ratio sorting verify the rational witnesses. These bounds need not be tight and assume no external baseline scores or other subsets.
\paragraph{Other budgets and pools.}
We reuse the selected SWE-bench nulls, refitting multipliers separately at each budget from 1 through 425. For a Pearson correlation floor $\rho$ on binary outcomes, hold the common success total $M=k+h$ fixed. Replace $k$ by $\min(k,\lfloor(1-\rho)M(n-M)/n\rfloor)$ and reset $h=M-k$ in each mixture component. This enforces $1-nk/[M(n-M)]\ge\rho$. All 74 alternatives meet both floors. For $\rho=.30$ we refit through budget 287. The first budget these bounds do not exclude is 246. For LiveBench and web agents, use the second grid with $(d,u)$ in $(0,0),(1,0),(3,1),(6,2),(12,3),(24,5),(40,6)$ and a three-point mixture with $k=\min(\lfloor n/3\rfloor,m-6,n-m-6)>0$ and shifts $0,\pm5$.
\subsection{A single observed score pair}\label{app:point}
For the totals in Figure~\ref{fig:equal}, $J$ can take any odd value from 9 through 75. Evaluating the two-sided exact McNemar tail $2\Pr\{\mathrm{Bin}(J,1/2)\le (J-9)/2\}$ gives a discrete set with endpoints .00391 and .35570. Conservative McNemar therefore defers. A bound on how often a rule can declare A at this one observation requires a different calculation.

Let $h(x,y)$ be the probability of calling A. If $h$ increases weakly in $x$ and decreases weakly in $y$, every tied pool satisfies
\[
 h(67,58)\Pr(A_b\ge67,B_b\le58)\le\alpha .
\]
For $(w,l,a,f)=(187,187,126,0)$ the event has probability .08454106 by the joint law above, giving $h(67,58)\le .295715$. Thus a monotone two-score rule can declare A at these scores with probability at most 29.58\%. The power bounds in Table~\ref{tab:reports} do not require this monotonicity. Even restricting validity to nonnegative association, the tied pool $(117,117,196,70)$ gives probability .03148794 and $h(67,58)\le .793955$. These are upper bounds at one observation, not power bounds.

\subsection{Four paired outcomes}

For a task comparison let $a$ of the $h=n-w-l$ neutral records be joint successes. Given $j$ decisive observations, the $b-j$ neutral observations form a uniform sample from those $h$ records. Their joint success count contains information about $h$, so a bound for $(J,D)$ does not automatically apply to a table retaining both neutral categories.

For each balanced multiplier at $k$ wins and $k$ losses, set $h_0=n-2k$ and write $ah_0=xh+y$ with $0\le y<h$. Split its weight between nulls with $x$ and $x+1$ joint successes in proportions $(h-y)/h$ and $y/h$. Omit zero weights. Apply Proposition~\ref{prop:finite} with the four counts as the observation. Compute each mass as the product of four binomial coefficients divided by $\binom nb$ and take the positive part separately at each table. This construction is used for $h>0$, which holds in every evaluated task pair. Any nonnegative split gives a valid certificate. This one follows the alternative's division of the neutral records.

At 160 reads the four-cell bound averages at most 47.583623\% versus 47.552669\% for Mono, leaving at most .031 points on average and .115 on any pair. The three-count upper bound averages 47.583038\%. Prior knowledge of a marginal score changes this experiment.

\subsection{Three different oracle comparisons}

Table~\ref{tab:budget} averages power in the true direction at a common budget. Every rule controls both errors on every pool. A pair-specific oracle may choose its test separately for each true table.

The common lead-only rule sees no pair identifier and reverses decisions when the lead changes sign. Orienting each alternative toward its winner gives the mixture $\bar p(d)=m^{-1}\sum_{u=1}^m p_u(d)$ for $m$ pairs. Apply Eq.~\ref{eq:cert} to this mixture. Symmetry is an explicit restriction here since averaging with a reflection may change power. Pair-specific bounds impose no symmetry.

\paragraph{Excluding smaller budgets.}
For full counts, an extra observation can always be discarded by drawing a uniform subsample from the counts. Thus one exclusion at the preceding budget suffices. For the net-only classes this argument would require information that has already been discarded. We check every smaller positive budget. At zero reads size alone precludes the targets.

We first use a single balanced null with the likelihood-ratio boundary multiplier, then a numerical mixture if needed. We evaluate Eq.~\ref{eq:cert} over the full support with exact masses, including zero null masses. Pair-specific exclusions also exclude common rules. Beyond the pair-specific minimum we check $\bar p$ directly.

\paragraph{Constructing witnesses.}
For lead-only rules, force wins above $r$ and reflect positive-lead decisions. Probability denominators are $10^{10}$ (separate) and $10^{12}$ (shared). Nonmonotone entries require checking every nonpositive pool unless positive sample mass is already at most $\alpha$.

For full-count feasibility at 384 and 412, mix positive thresholds of compatible parity on $D$ at each $j$, allowing unused mass. Monotonicity at fixed $j$ reduces checks to the $n+1$ populations $H_K$. These witnesses need only $(J,D)$. Elsewhere Mono itself suffices.

For the 74 SWE-bench pairs, the full-count upper bounds at 159 and 383 tasks are 47.40670\% and 79.89112\%. Feasible tests at 160 and 384 attain 47.55267\% and 80.01101\%. We use unrounded targets throughout.

\paragraph{Fixed baselines.}
For Adjusted, Scaled and Tie-aware, we enumerate budgets from the full-count minimum up to the first crossing of each unrounded target. Adjusted on the 74 task pairs at 160 through 164 reads gives 47.0654, 46.6200, 47.4216, 46.8693 and 47.7736 percent. A first crossing cannot be found reliably by binary search.

\paragraph{Lead-only budgets.}
The mean upper bound through 381 tasks is at most 47.272\%. At 382 the target is attainable on average, though 39 of 74 pairs remain below their own Mono power at 160. At a common budget of 403 Net reaches 48.08\%, then falls to 47.09\% at 404.

\begin{figure*}[t]
\centering
\includegraphics[width=.98\linewidth]{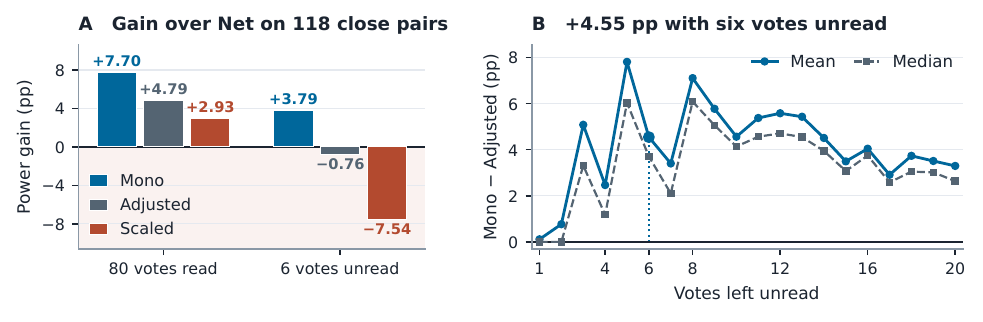}
\caption{\textbf{The 118 close pairs from the smaller Arena pools.} (A) Mean power relative to Net. (B) Within-pair differences between Mono and Adjusted. With six votes unread, 85 pairs gain over one point and none lose that much.}
\label{fig:regimes}
\end{figure*}

\section{A guarantee before observing any labels}
\label{app:budgets}

For $|s|\ge\lceil .03n\rceil$ require power at least $4/5$ on both signs. Under uniform permutation, padding and shuffling simulate capped adaptive procedures from counts. Reflection and averaging preserve feasibility.

For $o=(j,d)$ write $\bar o=(j,-d)$ and let $p_o$ be the chance of a positive declaration. Set $p_o=1$ at $d>r$ and zero at $d<-r$ without loss. Otherwise require $p_o\ge0$ and $p_o+p_{\bar o}\le1$. For every population use Eq.~\ref{eq:mass} to require size at most $1/40$ on nonpositive leads and power at least $4/5$ on qualifying positive leads. After substituting forced calls write these inequalities as $Cp\ge h$. For any nonnegative vector $y$, let $c=C^\top y$. On a two-cell reflection orbit the maximum contribution to $c^\top p$ is $\max(0,c_o,c_{\bar o})$. On a singleton it is $\max(0,c_o)/2$. A sum strictly below $y^\top h$ proves infeasibility.

At each $n=161,\ldots,318$ we verify such a certificate one read below a feasible budget. The number of unread records at the optimum ranges from three to twelve. For a monotone rule at any given $K$, it suffices to check the smallest qualifying number of wins, $\lceil(K+\lceil .03n\rceil)/2\rceil$, when feasible. Generic Mono passes at 153 sizes. At $n\in\{309,311,313,315,317\}$ we add the power constraints to the design and verify the resulting table with integer masses. Only the planning experiment uses the additional constraints.

For net-only rules, first sum coefficients sharing $d$. Net misses the minimum at 29 sizes. At 24, another net-only table succeeds at the optimum. The other five have separate infeasibility certificates and Net succeeds one read later. This excludes randomized functions of the final lead only, without partial sums or stopping times.

For even binary pools the hypergeometric likelihood ratio increases with the observed wins, so a randomized upper tail is optimal \citep{np}. For 132 versus 128 wins in 256 votes, the optimal randomized tail reaches .774332 at 248 reads (Figure~\ref{fig:planning}A), bounding uniform power since binary pools qualify. At 249 the ceiling .81068752 exceeds Mono's guarantee by less than $2\cdot10^{-8}$.

\section{Asymptotic power of Adjusted}
\label{app:bridge}

Here $b,r\to\infty$ as in Theorem~\ref{thm:frac}. Consider the standardized score in Appendix~\ref{app:base}. For comparisons across designs rescale to
\[
 Z_m=\frac{D}{H}\sqrt{\frac{\max(b,m)}{\max(J,m)}} .
\]
This common factor leaves the exact finite test unchanged. The thresholds below apply only to unforced calls. On a null, forced positive calls are impossible. Under local alternatives $r/H\to\infty$ makes them negligible.

For Adjusted, let $m=\lceil b/H\rceil$. Then $m/b\to0$ and $mr/n\ge H\to\infty$. On a balanced null sequence write $\lambda_n=H^2K/n$. If $\lambda_n$ stays bounded, $D$ is tight by its variance and the denominator of $D$ in $Z_m$ is at least $\sqrt{mr/n}\to\infty$. If $\lambda_n\to\infty$, the finite population central limit theorem applies to $D/\sqrt{\lambda_n}$, since $K\min(b,r)/n\to\infty$. Also $J/(bK/n)\to1$ in probability. Removing the floor then gives a standard normal limit. The floor only reduces positive tails. A dense balanced null attains the normal limit. Taking subsequences of maximizing nulls shows that the critical value tends to $z$. The floor vanishes relative to $J$ on every alternative in Theorem~\ref{thm:frac}, proving attainment. This argument applies to any floor satisfying $m/b\to0$ and $mr/n\to\infty$.

\begin{table*}[t]
\centering\small
\setlength{\tabcolsep}{2pt}
\begin{tabular*}{\linewidth}{@{\extracolsep{\fill}}lrrrrrrrrrrrr@{}}
\toprule
&\multicolumn{4}{c}{\textbf{Incumbent total}}&\multicolumn{4}{c}{\textbf{Adjusted}}&\multicolumn{4}{c}{\textbf{Mono}}\\
\cmidrule(lr){2-5}\cmidrule(lr){6-9}\cmidrule(l){10-13}
Update &Right&Err.&Cond.&Steps&Right&Err.&Cond.&Steps&Right&Err.&Cond.&Steps\\
\midrule
GPT ($+14$)&36.09&0.004&0.012&1,741.64&43.26&0.001&0.002&1,676.17&45.60&0.010&0.023&1,620.85\\
Opus ($-2$)&4.20&1.510&26.451&2,372.29&4.05&1.473&26.672&2,372.33&4.07&1.473&26.585&2,372.13\\
Opus ($+9$)&15.78&0.119&0.749&2,435.03&18.38&0.108&0.584&2,418.65&18.45&0.132&0.712&2,416.83\\
\bottomrule
\end{tabular*}
\caption{\textbf{Web updates in Table~\ref{tab:agents} order.} Original scoring gives the lead in tasks, correct and wrong calls per draw, and error among calls (\%). Steps use corrected scoring on the same trajectories, stopping on either declaration.}
\label{tab:details}
\end{table*}

\begin{table*}[t]
\centering\small
\setlength{\tabcolsep}{3pt}
\begin{tabular*}{\linewidth}{@{\extracolsep{\fill}}lrrrrrrrr@{}}
\toprule
&\multicolumn{4}{c}{\textbf{Stop on either declaration}}&\multicolumn{4}{c}{\textbf{Complete the winner's record}}\\
\cmidrule(lr){2-5}\cmidrule(l){6-9}
\textbf{Web update}&Incumbent&Adjusted&Mono&Saved&Incumbent&Adjusted&Mono&Saved\\
\midrule
GPT-5.6 $\to$ GPT-6 Astra&2,010.21&1,884.14&1,840.23&\textbf{169.98}&2,673.92&2,673.98&2,673.81&\textbf{0.11}\\
Opus 4.7 $\to$ 5&2,361.65&2,363.46&2,363.16&$-1.51$&2,387.81&2,388.29&2,387.99&$-0.18$\\
Opus 5 $\to$ 5.5&2,363.02&2,317.07&2,315.29&47.73&2,651.90&2,652.07&2,651.62&0.27\\
\bottomrule
\end{tabular*}
\caption{\textbf{Expected steps for the successor under two stopping policies.} After 55 of 173 tasks, a deferral always triggers completion. On the right, only declaring the incumbent stops evaluation early. Saved is the incumbent baseline's cost minus Mono's, computed before rounding. Appendix Table~\ref{tab:details} gives errors and rescoring results.}
\label{tab:agents}
\end{table*}

\section{Archives, selection and sensitivity}
\label{app:sources}

\paragraph{Public example.}
We aligned 1,960 SWE-bench Verified records from \href{https://huggingface.co/datasets/Exgentic/traces-v2/tree/57f41f452d50ccd31e0827dca702dde50bce2b92/data/train}{Exgentic traces v2} by task ID across 20 \href{https://huggingface.co/datasets/open-agent-leaderboard/results/tree/0e6034d9d4aad1dfa77480f6f62d007fe2f040e3/data}{Open Agent Leaderboard} configurations. Ten covered the same 100 tasks and seven had 100 completed sessions, yielding 21 pairs. Shuffling task IDs with Python seed 42 reproduces this subset. Figure~\ref{fig:equal} sums the binary \texttt{score} field. For GPT-5.2 with tool calling, 58 successes match the archive's \texttt{average\_score} (0.58). Its \texttt{benchmark\_score} is 0.57, the value reported for ReAct by \citet{bandel}.

\paragraph{Arena 140K.}
Of 135,634 records \citep{arena140}, 108,315 are first evaluations. Requiring a session, distinct models and matching nonempty initial user text leaves 108,307. Excluding accessible prior prompts leaves 107,268 (NFKC, case folding, normalized spaces). We sort by the SHA-256 hash of a fixed prefix and ID, then keep the first record per session and prompt (100,833). Paraphrases and users can recur. Ties and joint rejections are neutral. Only larger pools require five common opponents with ten encounters each against both systems. Mono declares on about 5\% of samples from the five tied pools.

At 160 reads Mono reaches 22.10\% on the four close pairs among the 20 most frequent Arena pairs and 64.48\% on the other 22 close pairs. Their median pool sizes are 253 and 175, respectively.

\paragraph{Composition checks.}
At 80 votes, Mono gains 1.26, 5.01 and 11.07 points over Net in larger pools with neutral shares below 20\%, 20--30\% and at least 30\%. Raising the share by about ten points at fixed lead increases this gain for all 51 weaker leads ($bs/(nH)\le z$) and 31 of 76 stronger leads.
At 80 votes we match pairs on $a_n$ and $b/n$ within .10 and .05, requiring four distinct systems and a neutral-share gap of ten points. We greedily minimize the sum of normalized differences within each panel and lead regime, breaking ties by index and removing both pairs. Systems can recur. Halving or doubling tolerances yields increases in all 14 or 30 weak smaller-pool matches, respectively. At default tolerances, 18 of 37 strong matches increase. Perturbations subtract $\lfloor n/20+1/2\rfloor$ from both $w,l$.

\paragraph{Arena 100K.}
Of 106,134 English records \citep{arena100}, 106,131 had distinct models, anonymous judgments and matching initial text. We excluded prior prompts, including those in 140K (101,990 left), and kept the earliest per prompt (87,415). We split at July 20, 2024 UTC, removed later records with early judge hashes (80,076) and kept the first per hash, pair and period (79,233). Reconstruction requires withheld indices and hashes. We required 100 early and 50 later votes. Of 24 pairs, 15 had 180 early votes or more. Two rankings reversed across periods. At 80 votes, Mono raised agreement with later winners from 67.04\% to 71.75\% over Net, but opposite calls also rose from 0.92\% to 1.97\%.

\paragraph{SWE-bench Verified.}
Of 46 dated mini-SWE-agent runs with summaries \citep{registry}, 41 have outcomes for 500 tasks. We compare runs within versions. The largest group has 13 runs. At 160 tasks, Mono declares a winner on 4.999\% of draws across four tied pairs. For the 41--40 pair, it errs on 2.095\% of draws and 41.37\% of declarations. The 74 non-ties average 5.76 points apart. For leads of 15--49 tasks, Mono reaches 55.23\% power against a 16.034\% two-score bound. Registry flags affect 38 of 51 other pairs and no primary pair, but cannot establish integrity.

\paragraph{Sensitivity to submission date.}
The February 17, 2026 batch of mini-SWE-agent 2.0.0 also appears in concurrent work \citep[2026]{aggregate}. At registry revision \texttt{958de2dd} we checked 13 run identifiers and reconstructed all 78 paired tables. Eleven runs were dated February 17, the others February 19 and 26. For the 53 non-tied pairs within the first batch, mean $U_2$, Adjusted and Mono at 160 tasks are 28.55\%, 51.88\% and 52.42\%. For the 21 non-ties involving a later run, the means are 16.72\%, 34.91\% and 35.26\%. This exploratory split shares tasks and systems. Snapshots may differ across studies.

\paragraph{Binary negative control.}
Keeping the earliest WebDev vote per session (time, then ID) \citep{webdev} gives 52 pairs with 10--21 votes, five tied. At $\lceil n/2\rceil$ Mono averages 35.99\% on non-ties versus 37.87\% for the binary test. At 160 of 500 the worst binary loss is at most .425 points.

\paragraph{Web agents.}
Mono versus $U_2$ gives 42.64\% vs.\ 26.00\% on nine same-interface pairs, 49.72\% vs.\ 30.11\% on the 20 non-ties after rescoring and 44.54\% vs.\ 20.83\% at 57 of 177 unfiltered tasks. Opus uses computer actions, the others function calls. In a cell of $m$ tasks costing $C$ steps, sampling $i$ leaves $C(1-i/m)$ expected successor steps. We average omitted steps over stopping events.

\paragraph{Near-complete evaluation.}
Scaled uses $\lceil\sqrt n\rceil$ as the floor inside Adjusted's square root. Its gain over Net changes from $+2.93$ points at 80 votes to $-7.54$ with six unread (Figure~\ref{fig:regimes}), or $+3.57$ to $-7.83$ on the 106 pairs with $n-6>80$.

\paragraph{LiveBench updates.}\label{app:updates}
Of 27 updates, 19 improve, six regress and two tie. On the 25 non-ties, Mono's power gain over the randomized incumbent test ranges from $-5.08$ to $+17.67$ points. The mean of the 25 pairwise conditional error rates is 7.17\%. Pooling declarations gives 1.08\% error, or 2.05\% including ties (Table~\ref{tab:update}). On the five pairs one or two tasks apart, Mono defers on 94.03--94.89\% of draws and errs on 1.23--1.95\%. These are the only pairs among the 25 with conditional error above 20\%.

\paragraph{Web update costs.}
GPT-6 Astra solves 20 tasks missed by GPT-5.6 and misses six solved by GPT-5.6. A full run uses 2,674 agent steps. The 0.11 steps saved under the complete-winner policy come entirely from erroneous early rejections of the successor. For Opus 4.7 to 5, the original scoring gives a two-task regression. Mono errs on 1.47\% of draws and 26.6\% of declarations (Table~\ref{tab:details}). The corrected scoring gives a tie, so either declaration is wrong.

\paragraph{Ambiguous McNemar decisions.}
For each draw, we ask whether two paired tables consistent with the reported totals yield different rejection decisions at the two-sided 5\% level. Table~\ref{tab:ambiguity} averages this event over draws, weighting non-tied pairs equally. It is distinct from a ranking reversal. For example, both compatible tables may have A ahead, yet only one supports declaring A. A conservative test defers in such cases and whenever every pairing fails to reject.

\begin{table}[ht]
\centering\small
\begin{tabular*}{\linewidth}{@{\extracolsep{\fill}}lrrr@{}}
\toprule
Panel & Ambiguous & Defer & Power\\
\midrule
SWE-bench &47.28&87.23&12.77\\
\quad Feb.\ 17 &48.20&84.88&15.12\\
\quad Later &44.96&93.15&6.85\\
\midrule
LiveBench &46.72&77.66&22.34\\
Web agents &38.70&94.94&5.06\\
Updates &30.54&93.18&6.82\\
\bottomrule
\end{tabular*}
\caption{\textbf{McNemar decisions from two totals} (\%). Ambiguity refers to compatible pairings. Deferral and power refer to Conservative McNemar at the budgets in Table~\ref{tab:reports}. Wrong calls account for less than 0.001\% of draws on average in each panel. Indented rows split SWE-bench by date. Later means at least one run after February 17. Updates overlap LiveBench.}
\label{tab:ambiguity}
\end{table}

\begin{table*}[t]
\centering\small
\begin{tabular*}{\linewidth}{@{\extracolsep{\fill}}lrrrrrrrr@{}}
\toprule
&&&\multicolumn{3}{c}{Sample ranking (\%)}&\multicolumn{3}{c}{Mono decision (\%)}\\
\cmidrule(lr){4-6}\cmidrule(l){7-9}
Pool & Pairs & Drift (pp) & Correct & Tie & Reversed & Correct & Wrong & Defer\\
\midrule

SWE-bench, $160/500$ &74&2.34&87.35&3.67&8.98&47.55&0.25&52.20\\
LiveBench, $73/228$ &1,471&3.74&90.61&2.86&6.52&60.22&0.18&39.60\\
\bottomrule
\end{tabular*}
\caption{\textbf{Score fidelity and decision reliability.} Equal weight per non-tied pair. Ranking uses only the sign of the sample lead. Mono can also defer on a nonzero lead. All rates are unconditional over samples and any test randomization.}
\label{tab:drift}
\end{table*}

We sum the joint score law for Table~\ref{tab:ambiguity} and independently enumerate four-cell tables. At fixed lead $d>0$, the fair-binomial upper tail is nondecreasing in steps of two in $J$. Using the largest feasible $J$ reproduces both directional call probabilities exactly.

\paragraph{The cost of a conservative decision.}
Revealing $J$ raises mean McNemar power from 15.12\% to 39.14\% for the 53 February 17 pairs and from 6.85\% to 21.57\% for the 21 later comparisons. Paired McNemar exceeds the two-score bounds by over 10.58 and 4.85 points, respectively.

\section{Score drift and ranking reversals}
\label{app:drift}
For each system with $m$ successes, $T\sim\mathrm{Hypergeom}(n,m,b)$ gives its sample count. Table~\ref{tab:drift} averages $100\mathbb E|T/b-m/n|$ across both systems. With A the full winner, sum Eq.~\ref{eq:mass} over $D<0$ for reversals and $D=0$ for ties.

\paragraph{Matched comparisons.}
We matched absolute full gaps exactly and mean drift within 0.05 points, requiring disagreement rates at least five points apart. Across 3,617 LiveBench contrasts (1,185 pairs), both groups averaged 3.80 points of drift. With greater disagreement, reversal rates rose from 9.08\% to 11.47\%, increasing in every contrast. Halving or doubling the tolerance preserved the direction in all 2,305 or 5,174 contrasts. SWE-bench yielded two matches (17.02\% vs.\ 19.63\%). Contrasts count equally and share pairs and tasks.

Requiring identical ordered full scores leaves 256 contrasts involving 335 pairs. Each model then has the same marginal distribution of sample scores across the two comparisons. Reversal rates increase by 1.94 points on average. We interpolate at ranks $1+255p$ for quantile $p$. Table~\ref{tab:equalfull} shows the largest difference (12.61 points), selected retrospectively, for LearnLM 1.5 Pro Experimental against Gemini 1.5 Pro 002 and Gemini 2.0 Flash-Lite Preview 02-05.

\begin{table}[ht]
\centering\small
\begin{tabular*}{\linewidth}{@{\extracolsep{\fill}}lrr@{}}
\toprule
Opponent & 1.5 Pro & 2.0 Flash-Lite\\
\midrule
LearnLM only &12&31\\
Opponent only &7&26\\
Both &97&78\\
Neither &112&93\\
Disagreements $K$ &19&57\\
\midrule
SD of gap (pp) &2.78&4.83\\
LearnLM trails (\%) &14.97&27.58\\
Sample tie (\%) &14.56&10.18\\
LearnLM leads (\%) &70.46&62.23\\
\bottomrule
\end{tabular*}
\caption{\textbf{Identical full scores on LiveBench.} LearnLM leads both Gemini systems by 109 to 104 on 228 tasks. Percentages refer to a uniform sample of 73 tasks, before any decision rule is applied.}
\label{tab:equalfull}
\end{table}

\section{Using the full incumbent score}\label{app:joint}
Let the incumbent succeed on $M$ tasks and fail on $N=n-M$. Condition on sampling $h$ successes and $t=b-h$ failures. Defer if $ht=0$. Given $w$ full gains and $l$ losses for the challenger, sampled gains $X$ and losses $Y$ are independent hypergeometrics with parameters $(N,w,t)$ and $(M,l,h)$.

Conditional uses $X-Y$, observable from sample totals. Joint uses the paired counts to estimate full gains $G=NX/t$ and losses $L=MY/h$. Its score is
\[
 (G-L)/\sqrt{\max\{G+L,n\lceil b/H\rceil/b\}}.
\]
Both scores increase with $X$ and decrease with $Y$. For each $h$ and direction we calibrate a randomized positive-tail cutoff for the signed score over $w=l=0,\ldots,\min(M,N)$, using the most restrictive cutoff. When $w\le l$, reducing losses to $w$ can only increase the chance of declaring the challenger by coupling. The reverse argument covers the incumbent. Averaging over $h$ therefore preserves the directional error guarantee. At the budget in Table~\ref{tab:update}, Joint minus Mono ranges from $-3.77$ to $+9.60$ points across the 25 non-ties. We enumerate both conditional laws and weight by $\binom Mh\binom Nt/\binom nb$.

\end{document}